# Omega Tide on Tranquillitatis II
# Digit Recall Across 4,096 Tokens with 512 Bytes of State

*Language prediction, per-stream state and delayed recall across thirteen systems*

**Yide Lin** **WhiteMoonsoil Ω-Lab Research Team**
Jilin WhiteMoonsoil Technology Co., Ltd.

## Abstract

We evaluate Omega Tide, a model built on Tranquillitatis II, on language prediction and delayed recall. Tide scored **2.2381 bits per byte** on a shared panel of 192 documents and **2.3745** on a fresh sample of the same size. With 512 bytes of persistent state per language stream, it recovered the correct digit in **120 of 120** trials after a gap of 4,096 tokens. A separate bilingual test yielded 121 correct pairs in 128 histories. On LAMBADA, Tide completed only 27 of 3,849 targets without supplied candidates.

## 1 Introduction

A model can recover a digit from a long passage yet fail to supply the final word of a story. These tasks ask different questions about how the model uses its history. We measure both alongside the probability it assigns to ordinary text.

Tranquillitatis names the architecture and Omega Tide names the system evaluated here. Building on our studies of language [1] and motion [2], we also examine how far its results extend to dialogue and other signals.

**Table 1.** Language prediction and delayed recall across thirteen systems. Panel BPB uses the same 192 documents. Book BPB and final state use one continuous book. At a gap of 4,096 tokens, a pair passes if both versions receive the correct digit. LAMBADA counts exact greedy completions. Lower BPB and higher hit counts are better.

| System | Panel BPB ↓ | Book BPB ↓ | Final state | Digits at 4,096 ↑ | Pairs at 4,096 ↑ | LAMBADA ↑ |
|---|---:|---:|---:|---:|---:|---:|
| Omega Tide | 2.2381 | 2.8278 | 512 B | 120/120 | 60/60 | 27/3,849 |
| Ω-II-R | 2.5986 | 3.1970 | 512 B | 4/120 | 0/60 | 0/3,849 |
| Ω-II | 2.6563 | 3.2723 | 512 B | 13/120 | 0/60 | 0/3,849 |
| Ω-I | 2.5996 | 3.1908 | 512 B | 6/120 | 0/60 | 0/3,849 |
| Ω-MT | 2.6579 | 3.2723 | 512 B | 12/120 | 0/60 | 0/3,849 |
| Transformer | 2.8209 | 3.5724 | 100.9 MiB | 0/120 | 0/60 | 0/3,849 |
| Mamba-2 | 2.7248 | 3.2569 | 214 KiB | 0/120 | 0/60 | 1/3,849 |
| RWKV-7 | 2.6408 | 3.2045 | 34 KiB | 2/120 | 0/60 | 2/3,849 |
| GLA | 2.8052 | 3.3576 | 16 KiB | 0/120 | 0/60 | 0/3,849 |
| Gated ΔNet | 2.7552 | 3.2929 | 41 KiB | 0/120 | 0/60 | 0/3,849 |
| GRU-FF | 2.7275 | 3.2693 | 512 B | 10/120 | 0/60 | 0/3,849 |
| LSTM-FF | 2.7419 | 3.3228 | 512 B | 4/120 | 0/60 | 0/3,849 |
| Channel Δ | 2.7174 | 3.2519 | 41 KiB | 9/120 | 0/60 | 0/3,849 |

### 1.1 What the comparison establishes

Tide has the lowest coding cost on both texts in Table 1. The next lowest panel score is 2.5986 for Ω-II-R. On a fresh draw, the difference between these two systems narrows from 0.3605 to 0.2315 bits per byte. Only these two systems were compared on that draw. Table 1 compares complete systems, including any task-specific processing. Training and inference differ across systems. The results cannot isolate the contribution of the architecture.

### 1.2 What the counts mean

Each of three fits answers the same 40 digit questions and 1,283 LAMBADA items. The 120 digit results therefore cover 20 distinct pairs. A score of 60/60 requires the prediction to change correctly on every pair for every fit. The gap counts intervening text. Final state measures retained history per stream at the end of the book. It includes all stored history used for later predictions. Shared weights, fixed vocabulary data and temporary working memory are excluded.

# 2 Coding cost on matched text

## 2.1 Which panel answers which question?

The comparison panel places all thirteen systems on common material. It contains 64 passages each from TinyStories, Chinese FineWeb2 and English FineWeb-Edu. We retained this panel for continuity with the earlier evaluation. Its results were already known when we selected Tide.

## 2.2 Scoring

We score 64 target tokens after 128 context tokens per short passage. Bits per byte (BPB) equals the sum of negative base-two log probabilities divided by the number of target bytes. We pool bytes within each fit and then average over three fits. A lower value assigns more probability to the observed text.

**Table 2.** Three distinct panels of 192 documents each. Change is Tide minus Ω-II-R in BPB. The last column counts documents on which Tide has lower loss after averaging fits. Intervals are paired and pointwise.

| Panel | Ω-II-R | Omega Tide | Change | 95% interval | Lower loss |
| --- | ---: | ---: | ---: | ---: | ---: |
| Comparison | 2.5986 | 2.2381 | −0.3605 | [−0.3996, −0.3267] | 190/192 |
| Fresh | 2.6060 | 2.3745 | −0.2315 | [−0.2661, −0.2000] | 177/192 |
| Original | 2.6078 | 2.2852 | −0.3226 | [−0.3544, −0.2936] | 181/192 |

We held out the fresh panel specifically for Tide. The original panel predates Ω-II-R, the retrained second-generation language model. Ω-I and Ω-II are the original first- and second-generation models. Ω-MT is the earlier joint model. Within a row, all systems predict the same text.

We resample whole documents within each domain and keep all three fits together. The intervals measure variation across documents conditional on the fitted systems. A passage can count once toward the last column even when its byte length gives it more weight in BPB.

**Table 3.** Scored text and coding cost across ten collections. Each BPB is the mean of three pooled scores. The panels differ in size and may share material. Each row is a separate comparison.

| Collection | Target bytes | Ω-II-R | Omega Tide |
| --- | ---: | ---: | ---: |
| Earlier comparison, 192 | 38,121 | 2.59862 | 2.23808 |
| Fresh draw, 192 | 37,166 | 2.60599 | 2.37452 |
| Original panel, 192 | 37,472 | 2.60781 | 2.28522 |
| Follow-up I, 192 | 37,828 | 2.55717 | 2.20352 |
| Follow-up II, 192 | 38,047 | 2.57912 | 2.23379 |
| Short windows, 384 | 76,060 | 2.57637 | 2.25695 |
| One continuous book | 145,892 | 3.19701 | 2.82782 |
| Chinese articles, 24 | 185,568 | 3.92973 | 3.27313 |
| English articles, 24 | 205,247 | 2.52457 | 2.35093 |
| Six complete books | 996,869 | 3.23959 | 2.78007 |

## 2.3 Longer documents

The continuous-book score covers 145,892 target bytes from *Devil’s Ford*. Each system reads the book in order. In a second evaluation we restart every 128 tokens with the preceding token available. The restart raises Tide’s BPB from 2.8278 to 2.9166. The difference describes the effect of that restart on this book.

The six-book collection covers more bytes but still samples only six books. We therefore treat it as a separate result. The collections in Table 3 can overlap and cannot be pooled as independent replications.

## 2.4 Earlier comparisons

On the original panel Ω-II scored 2.6605 BPB, compared with 2.6121 for Ω-I. On the comparison panel, Ω-II-R and Ω-I scored 2.5986 and 2.5996. Their paired difference was −0.0010 BPB with a 95% interval from −0.0039 to +0.0021.

The comparison includes local implementations of published architectures [19–21, 23–25]. Tide uses about 2.56 million parameters for language and 3.31 million across the joint model, counting shared weights once. The other language systems use about 2.55 million each.

## 2.5 Training exposure

Each base fit used 524,288 next-token targets. Each Tide fit also received 1,902 updates across twelve signal tasks, revisiting 30,432 text positions for auxiliary supervision. These positions came from the training corpus.

Further training shared across the three Tide fits reused the language sample for 1.57 million target presentations and included about 1.89 million auxiliary classification examples counting repeats, including synthetic examples. Total training budgets differ.

# 3 Where the comparisons change

## 3.1 Three text domains

Tide has the lowest BPB in each of the three domains on the common panel. The largest absolute reduction relative to Ω-II-R is on Chinese text, from 3.8949 to 3.1239. The reduction on English FineWeb-Edu is 0.2117 BPB.

## 3.2 Interpretation across languages

The mix of bytes per token differs by language. A pooled BPB is a byte-weighted summary. Averaging the three domain scores without their byte counts would answer a different question.

**Table 4.** BPB by domain on the common comparison panel. Each domain contributes 64 short passages. The final two columns report the separate original panel and the book with periodic restarts.

| System | Comparison | Stories | Chinese | English | Original | Book, reset |
|---|---:|---:|---:|---:|---:|---:|
| **Omega Tide** | 2.2381 | 1.4199 | 3.1239 | 2.2702 | 2.2852 | 2.9166 |
| Ω-II-R | 2.5986 | 1.5757 | 3.8949 | 2.4819 | 2.6078 | 3.2112 |
| Ω-II | 2.6563 | 1.6522 | 3.9514 | 2.5228 | 2.6605 | 3.2860 |
| Ω-I | 2.5996 | 1.5761 | 3.9023 | 2.4781 | 2.6121 | 3.2130 |
| Ω-MT | 2.6579 | 1.6553 | 3.9512 | 2.5245 | 2.6621 | 3.2864 |
| Transformer | 2.8209 | 1.8285 | 4.1034 | 2.6870 | 2.8367 | 3.4678 |
| Mamba-2 | 2.7248 | 1.6534 | 4.0891 | 2.5971 | 2.7383 | 3.2732 |
| RWKV-7 | 2.6408 | 1.6106 | 3.9658 | 2.5070 | 2.6532 | 3.2273 |
| GLA | 2.8052 | 1.7796 | 4.1385 | 2.6601 | 2.8225 | 3.3712 |
| Gated ΔNet | 2.7552 | 1.6755 | 4.1477 | 2.6117 | 2.7689 | 3.3001 |
| GRU-FF | 2.7275 | 1.7283 | 4.0458 | 2.5703 | 2.7292 | 3.2813 |
| LSTM-FF | 2.7419 | 1.7525 | 4.0492 | 2.5845 | 2.7517 | 3.3323 |
| Channel Δ | 2.7174 | 1.7129 | 4.0377 | 2.5634 | 2.7229 | 3.2665 |

## 3.3 Controlled recall

Each pair has two versions of the same question context with different correct digits. The question stays fixed. We give credit for a pair only if the highest-ranked answer is correct in both versions. The model can select any token in its vocabulary.

## 3.4 Completion in natural text

LAMBADA [5] asks for the missing final word of a passage. A greedy completion must match every target token. In a separate condition we restrict the available answers to candidates drawn from the passage. A candidate hit cannot count toward the greedy total.

**Table 5.** Digit recall at three gaps and word completion on LAMBADA [5]. Each digit column counts correct answers out of 120. The last two columns count exact completions out of 3,849 with and without a supplied choice set.

| System | Gap 0 | Gap 128 | Gap 4,096 | Greedy | With candidates |
|---|---:|---:|---:|---:|---:|
| **Omega Tide** | 120 | 120 | 120 | 27 | 1,293 |
| Ω-II-R | 6 | 5 | 4 | 0 | 1,066 |
| Ω-II | 12 | 13 | 13 | 0 | 1,091 |
| Ω-I | 8 | 7 | 6 | 0 | 1,047 |
| Ω-MT | 14 | 12 | 12 | 0 | 1,093 |
| Transformer | 0 | 3 | 0 | 0 | 1,057 |
| Mamba-2 | 0 | 0 | 0 | 1 | 1,075 |
| RWKV-7 | 8 | 3 | 2 | 2 | 1,082 |
| GLA | 0 | 0 | 0 | 0 | 1,089 |
| Gated ΔNet | 0 | 0 | 0 | 0 | 1,091 |
| GRU-FF | 4 | 7 | 10 | 0 | 1,134 |
| LSTM-FF | 4 | 4 | 4 | 0 | 1,108 |
| Channel Δ | 12 | 9 | 9 | 0 | 1,073 |

The digit test gives a sharp distinction on the tested questions. It also reaches its ceiling for Tide. On natural passages the difference between the two completion conditions is much larger than the difference between the fitted systems under greedy decoding. For Tide, the candidate condition yields 1,293 exact answers against 27 without a list.

# 4 When does the answer follow the evidence?

## 4.1 A bilingual test of identity

We evaluated 64 English and 64 Chinese histories. In each history two people share a given name. The question identifies one of them. When the target’s value changes, the correct answer changes with it. A separate edit changes the other person’s value and leaves the correct answer unchanged.

## 4.2 Correct answers and ambiguity

With 4,096 intervening tokens, Tide answered both target versions correctly for 121 of 128 histories. It also answered the third version correctly on those histories. The paired counts were 64 of 64 in English and 57 of 64 in Chinese. Each fit saw the same histories and obtained the same counts.

The result depends on the wording. When a question used an unfamiliar term for the requested attribute, no history passed all three versions. When the question left two people indistinguishable by name, Tide supplied a digit in four of 128 histories. Correctly answering a clear question and declining an ambiguous one require separate checks.

On a prespecified subset with a longer gap of 16,384 tokens, Tide passed 16 of 16 pairs. Only the first eight histories in each language entered that subset. It gives little information about accuracy over arbitrary questions or about the amount of competing information the system can handle.

## 4.3 Exchanging words in a passage

We selected 274 LAMBADA passages with two capitalized forms of equal token length. Each form occurs once before the final 32 tokens. We exchanged their earlier positions while leaving the ending unchanged. In the two-way test we score the full continuation probability of each form. In free completion we remove the choices.

**Table 6.** Matched word exchanges. Original and Exchanged count correct two-way choices. Both requires both choices, Reverse counts two wrong choices and Same counts an unchanged choice. Free requires both full-vocabulary completions to match. Each row covers 822 pairs.

| System | Original | Exchanged | Both | Reverse | Same | Free |
| --- | ---: | ---: | ---: | ---: | ---: | ---: |
| **Omega Tide** | 423 | 376 | 219 | 242 | 361 | 7 |
| Ω-II-R | 371 | 449 | 2 | 4 | 816 | 0 |
| Ω-II | 385 | 439 | 4 | 2 | 816 | 0 |
| Ω-I | 362 | 459 | 4 | 5 | 813 | 0 |
| Ω-MT | 382 | 441 | 5 | 4 | 813 | 0 |
| Transformer | 372 | 452 | 2 | 0 | 820 | 0 |
| Mamba-2 | 385 | 437 | 1 | 1 | 820 | 0 |
| RWKV-7 | 367 | 455 | 0 | 0 | 822 | 0 |
| GLA | 367 | 455 | 0 | 0 | 822 | 0 |
| Gated ΔNet | 366 | 455 | 0 | 1 | 821 | 0 |
| GRU-FF | 378 | 442 | 0 | 2 | 820 | 0 |
| LSTM-FF | 383 | 438 | 0 | 1 | 821 | 0 |
| Channel Δ | 371 | 451 | 1 | 1 | 820 | 0 |

## 4.4 Why the reverse count matters

On the two-way test, Tide follows the intended exchange in 219 pairs. It follows the reverse correspondence in 242 and gives the same answer in 361. The reverse count exceeds the correct count. Choosing the earlier occurrence alone would pass 158 of 274 pairs per fit.

## 4.5 The cost of removing the choices

In free completion Tide matches both targets only seven times in 822 evaluations. Correctly changing a digit in a controlled question does not establish that a model can choose the right word from a natural passage. The response format is part of the result.

# 5 Chinese dialogue

## 5.1 Tracking six fields

CrossWOZ [3] contains 5,012 training, 500 development and 500 test dialogues. At each turn we evaluate the names of a restaurant, an attraction and a hotel, together with the recommended dishes, visit duration and hotel price. The reference is the annotated search state before constraints are relaxed.

## 5.2 Comparing output formats

Two specialist systems predict the fields directly. We ask one frozen Tide fit for each field in text, using the same recorded conversation. Each answer must match the value and end correctly. A blank field requires immediate termination. Errors can therefore arise from either the content or the required format.

**Table 7.** CrossWOZ test conversations [3]. Earlier and Revised are dialogue specialists. Omega Tide answers in text. A transition passes when both endpoints are correct. For the last two rows a smaller count is better.

| Outcome | Eligible | Earlier | Revised | Omega Tide |
|---|---:|---:|---:|---:|
| Every turn and field correct | 500 | 242 | 259 | 0 |
| Every field correct at a turn | 4,238 | 2,755 | 2,915 | 0 |
| Exact nonempty value | 6,155 | 4,900 | 5,122 | 0 |
| Value absent from training and development labels | 767 | 406 | 504 | 0 |
| First entry, both endpoints | 1,108 | 854 | 899 | 0 |
| Replacement, both endpoints | 114 | 34 | 41 | 0 |
| Clearing, both endpoints | 185 | 75 | 78 | 0 |
| Loss of a retained value ↓ | 4,933 | 18 | 25 | 0 |
| Incorrect filling of an empty field ↓ | 19,088 | 104 | 104 | 2,694 |

A previously correct value can be lost only after the model has supplied it correctly. Tide never supplied an exact nonempty value. Its zero in the retained-value loss row reflects the absence of opportunities for that error.

The revised specialist completes 18 dialogues that the earlier one misses and loses one that it completed. The net difference is 17 of 500 dialogues, or 3.40 percentage points. A paired interval over whole conversations runs from +1.80 to +5.20 points.

**Table 8.** Names from previous turns and questions added to development histories. The target includes the prescribed wording and termination. Each row gives the number of correct responses.

| Request | Eligible | Revised | Omega Tide |
|---|---:|---:|---:|
| Earlier name, short answer | 512 | 466 | 0 |
| Earlier name, sentence | 512 | 467 | 0 |
| Earlier name, both forms correct on the same request | 512 | 463 | 0 |
| Added questions, short answer | 840 | 755 | 0 |
| Added questions, sentence | 840 | 749 | 0 |
| Added questions, delayed value in short form | 420 | 352 | 0 |
| Added questions, empty field in short form | 420 | 403 | 0 |

## 5.3 Asking for a previous name

The original requests come from 294 test dialogues. We require that the name appear earlier and be absent from the current user turn and the preceding system reply. The added questions use a separate set of histories.

## 5.4 Replying without a field prompt

A name in a reply can be an incidental match. Tide repeats a three-character fragment at least three times in 4,150 replies. Only three replies end normally. None matches the full reference reply.

**Table 9.** Replies to all 4,238 test turns. The same specialist defines the subsets of 80 and four values for all systems. A response can mention several eligible values.

| Outcome | Earlier | Revised | Omega Tide |
|---|---:|---:|---:|
| Mentioned among 80 correctly stored reference values | 10 | 14 | 16 |
| Mentioned among all 104 reference values | 11 | 15 | 21 |
| Mentioned among four stored values absent locally | 0 | 0 | 1 |
| Replies without normal termination | 396 | 664 | 4,235 |
| Replies with a three-character fragment repeated at least three times | 391 | 627 | 4,150 |
| Exact reply, all turns | 317 | 322 | 0 |

# 6 Evidence in passages and constructed histories

## 6.1 Birthplaces in biographical text

The DuIE test uses 2,331 excerpts grouped into 777 triples [4]. We ask about each person in two passage orders. A group requires four labeled answers and two abstentions. We score short answers separately from prescribed sentences.

## 6.2 Interpreting absent labels

A missing label leaves the real birthplace uncertain. The abstention criterion measures agreement with the annotation policy. An incomplete reply can fail even if it contains a plausible place. We use the same questions for the specialist and one frozen Tide fit.

**Table 10.** Birthplace questions on DuIE [4]. Each group contains two labeled cases and one unlabeled case, queried in two orders. A missed abstention includes failure to return the prescribed unknown response.

| System and answer | Labeled /3,108 | Missed abstentions /1,554 | Groups /777 |
|---|---:|---:|---:|
| Specialist, short | 2,600 | 142 | 490 |
| Specialist, sentence | 2,591 | 142 | 486 |
| **Omega Tide, short** | 0 | 1,554 | 0 |
| **Omega Tide, sentence** | 0 | 1,554 | 0 |

## 6.3 Conflicting statements

The two-city questions use histories that change who lives where. One of three people lacks a supported answer. The open-location panels include disagreements, withdrawal of a statement and repetition of a value.

## 6.4 Group scoring

The reference systems and wording differ across panels. Comparisons are meaningful within rows. In the five open-location panels, Tide completes none of 576 group evaluations. A zero group count alone would not establish that every individual question was missed.

**Table 11.** Additional tests of Chinese place names. A unit passes only if its required answers are all correct. The first two rows require 24 answers per family and the remaining rows require five correct target answers. Counts include three fitted models.

| Panel | Scoring unit | Evaluations | Reference | Omega Tide |
|---|---:|---:|---:|---:|
| Two cities, first wording | Family | 90 | 0 | 0 |
| Two cities, second wording | Family | 90 | 0 | 0 |
| Open locations, panel 1 | Group | 144 | 64 | 0 |
| Open locations, panel 2 | Group | 144 | 66 | 0 |
| Open locations, panel 3 | Group | 96 | 22 | 0 |
| Open locations, panel 4 | Group | 96 | 58 | 0 |
| Open locations, panel 5 | Group | 96 | 37 | 0 |

## 6.5 A separate comparison with Omega-1B

Our earlier report evaluated a larger first-generation system [1]. We matched the original target sequences and target byte counts to score Tide alongside two published checkpoints. The first row uses 36,514 target bytes. It is distinct from the 38,121 bytes in Table 1.

Omega-1B has lower coding cost on every row. The screened bilingual subset shares examples with its parent collection. The 24 book excerpts are also distinct from the continuous book in Table 1. Differences between the systems include training exposure, model size and the retained state budget.

**Table 12.** First-generation Omega-1B [1] and Tide on identical target bytes. The two Omega-1B columns denote billions of continuation targets. The screened subset is part of the bilingual collection. Training scale and state budgets differ.

| Collection | Items | Target bytes | Omega-1B, 6B | Omega-1B, 10B | Omega Tide |
|---|---:|---:|---:|---:|---:|
| Three domains | 192 | 36,514 | 1.35285 | 1.33868 | 2.31023 |
| Bilingual passages | 256 | 50,042 | 1.53152 | 1.48355 | 2.71911 |
| Screened subset | 177 | 35,310 | 1.50292 | 1.46587 | 2.60883 |
| Book excerpts | 24 | 138,195 | 1.57938 | 1.51254 | 2.32107 |

Our earlier study [1] also followed Omega-1B on 100 books from PG-19 [22]. We have no matched Tide result for those 100 full books. The excerpt scores in Table 12 cannot establish an ordering on the full books.

# 7 Recognition and forecasting

## 7.1 The comparison unit

Language, command recognition, activity recognition, motion forecasting and nine classification problems make up thirteen tasks. The motion task is evaluated on three collections. Tide uses the joint fit on these signal tasks. Evaluation identifies the task for each input.

## 7.2 Joint and separate training

The revised specialists were trained for one task each. In the joint and specialist comparison, the examples for a given task have the same order within each run. Joint training includes other tasks, so the total work differs. We compare three fits per system.

**Table 13.** Recognition and motion. The specialist column uses the revised comparison for each task. Change is in percentage points for recognition and relative percent for endpoint error. Intervals use the independent units named in the second column.

| Outcome | Unit | Ω-MT | Specialist | Omega Tide | Change | 95% interval |
|---|---:|---:|---:|---:|---:|---:|
| Commands ↑ | 371 speakers | 86.93 | 87.33 | 87.13 | −0.20 | [−0.77, +0.42] |
| Activity ↑ | 9 participants | 67.49 | 68.93 | 68.17 | −0.76 | [−1.59, +0.25] |
| SDD ↓ | 16 videos | 0.3217 | 0.3089 | 0.3137 | +1.56% | [+1.22, +1.90] |
| MOT15 ↓ | 6 videos | 6.7447 | 6.6686 | 6.7149 | +0.69% | [+0.22, +1.28] |
| MOT17 ↓ | 7 videos | 4.0774 | 4.1005 | 4.1007 | +0.01% | [−0.16, +0.38] |

## 7.3 Uncertainty by task

Commands are scored by clip and resampled by speaker. The activity score gives each participant equal weight. For motion, endpoint error at 32 frames is measured as a percentage of the image diagonal and averaged over videos. Percentage changes in that error are relative.

## 7.4 Changes from the specialists

The command and activity intervals include zero. The overhead motion estimate is 1.56% higher than the revised specialist’s error. Its interval excludes zero. An increase in endpoint error is a deterioration, even when its absolute size is small.

**Table 14.** Classification on the original partitions [6, 7]. Counts refer to individual examples. Accuracy weights examples equally and mean recall weights classes equally. Changes are in percentage points from the revised specialist.

| Dataset | Classes | Train | Test | Omega Tide accuracy | Change | Tide recall | Change |
|---|---:|---:|---:|---:|---:|---:|---:|
| Pen digits | 10 | 7,494 | 3,498 | 95.69 | −0.30 | 95.73 | −0.26 |
| Optical digits | 10 | 3,823 | 1,797 | 94.29 | −0.30 | 94.27 | −0.30 |
| Landsat | 6 | 4,435 | 2,000 | 88.18 | −0.02 | 86.03 | −0.23 |
| WiFi | 4 | 1,577 | 423 | 98.19 | +0.00 | 98.16 | +0.01 |
| MAGIC | 2 | 15,189 | 3,831 | 85.93 | +0.15 | 82.67 | −0.05 |
| FordA | 2 | 3,601 | 1,320 | 91.26 | +0.51 | 91.23 | +0.53 |
| Wafer | 2 | 1,000 | 6,164 | 94.54 | −0.69 | 77.38 | −3.47 |
| ItalyPowerDemand | 2 | 67 | 1,029 | 95.46 | +0.13 | 95.46 | +0.13 |
| Coffee | 2 | 28 | 28 | 94.05 | −1.19 | 93.59 | −1.28 |

## 7.5 Accuracy and class balance

On Wafer, Tide correctly classifies 94.54% of observations but averages 77.38% recall over classes. The corresponding reductions from the revised specialist are 0.69 and 3.47 points. Accuracy gives common classes more weight. Mean recall gives each class the same weight.

## 7.6 Individual margins

The study allowed a loss of three percentage points for recognition and a 10% increase in motion error. Of 23 signal point estimates, 22 fall within the margins against the revised specialists. Wafer mean recall misses by 0.47 points. These are individual checks on means, with no joint confidence claim.

Relative to the earlier joint system, Ω-MT, all 23 estimates meet the same margins. These two comparisons answer different questions. The earlier joint system provides a comparison across two training studies. The specialists show what can be achieved by training separately on each task.

# 8 Classification across nine datasets

## 8.1 Reading the two score tables

We use the supplied splits where available [6, 7]. For WiFi and MAGIC we set aside one fifth by hashing input vectors. The first five tasks cover pen motion, optical digits, satellite measurements, radio signals and simulated telescope observations. The remaining four are time series.

The two tables below use the same predictions. For each class we divide the number of correct predictions by the number of examples of that class. We then average those rates for Table 15. For Table 16 we divide the total number correct by the size of the test set.

**Table 15.** Mean class recall in percent. Solo and Joint are the original specialist and joint studies. Trees and SVC use the normalized observations. The last column is the revised joint system.

| Task | Trees | SVC | GRU | Solo | Joint | Omega Tide |
| --- | ---: | ---: | ---: | ---: | ---: | ---: |
| Pen trajectory | 97.09 | 98.34 | 95.94 | 96.27 | 95.84 | 95.73 |
| Optical digits | 97.66 | 97.31 | 94.62 | 94.14 | 94.44 | 94.27 |
| Landsat | 88.81 | 88.40 | 86.17 | 86.57 | 85.89 | 86.03 |
| WiFi rooms | 99.52 | 98.78 | 98.13 | 98.22 | 98.30 | 98.16 |
| MAGIC | 84.70 | 84.14 | 81.32 | 82.95 | 82.80 | 82.67 |
| FordA | 76.22 | 83.36 | 89.88 | 91.37 | 91.05 | 91.23 |
| Wafer | 98.75 | 99.12 | 67.30 | 77.17 | 76.42 | 77.38 |
| Italy power | 95.92 | 96.50 | 93.51 | 95.52 | 95.36 | 95.46 |
| Coffee | 100.00 | 93.33 | 88.03 | 87.52 | 88.80 | 93.59 |

## 8.2 The reference model matters

On Wafer the original joint model scores 76.42% mean class recall. Tide gains 0.96 points against that model while losing 3.47 points to the revised specialist. A claim about retention must identify the reference system.

On FordA the corresponding mean recalls for the two joint fits are 91.05% and 91.23%. On Coffee, the test set has only 28 items. A single decision changes a single fit’s accuracy by about 3.57 percentage points.

**Table 16.** Accuracy in percent on the same examples as Table 15. The original Joint column and Omega Tide correspond to separate training studies. Each neural result is a mean across three fits.

| Task | Trees | SVC | GRU | Solo | Joint | Omega Tide |
| --- | ---: | ---: | ---: | ---: | ---: | ---: |
| Pen trajectory | 97.03 | 98.31 | 95.92 | 96.25 | 95.79 | 95.69 |
| Optical digits | 97.66 | 97.33 | 94.64 | 94.16 | 94.45 | 94.29 |
| Landsat | 91.00 | 90.40 | 88.23 | 88.32 | 87.92 | 88.18 |
| WiFi rooms | 99.53 | 98.82 | 98.19 | 98.27 | 98.35 | 98.19 |
| MAGIC | 87.94 | 87.89 | 84.67 | 86.04 | 85.95 | 85.93 |
| FordA | 76.29 | 83.41 | 89.92 | 91.41 | 91.09 | 91.26 |
| Wafer | 99.55 | 99.61 | 92.72 | 94.52 | 94.52 | 94.54 |
| Italy power | 95.92 | 96.50 | 93.52 | 95.53 | 95.37 | 95.46 |
| Coffee | 100.00 | 92.86 | 88.10 | 88.10 | 89.29 | 94.05 |

## 8.3 Task-specific baselines

The tree and support vector baselines attain higher mean recall than Tide on several tasks, including both digit datasets. On FordA, Tide exceeds both of those baselines. The table gives no single model a lead across the nine datasets.

The one-task and joint columns from the historical study retain their original scores. The changes in Table 14 instead use the revised specialists. There is no pooled accuracy across datasets because their sizes and class distributions differ.

# 9 Speech and human activity

## 9.1 Recognizing spoken commands

The eight-word mini Speech Commands study [8] has 691 training speakers, 172 development speakers and 371 evaluation speakers. The evaluation set contains 2,196 clips. The target is the word spoken in each clip.

In the standalone comparison the recurrent specialist scores 86.93%. The revised specialist in Table 13 reaches 87.33%. Tide scores 87.13% in both tables. The different comparisons put that score on opposite sides of the specialist result.

**Table 17.** Command recognition accuracy in percent on the development and evaluation speakers. The three standalone comparisons predate the revised specialist in Table 13.

| System | Development | Evaluation |
| --- | ---: | ---: |
| **Omega Tide** | 86.23 | 87.13 |
| Recurrent reference | 85.88 | 85.97 |
| Recurrent specialist | 86.67 | 86.93 |
| GRU + FF | 83.32 | 84.24 |

## 9.2 Verifying identity

Speaker verification asks whether a query matches the enrolled speaker. Each identity has two enrollment recordings. Genuine and impostor comparisons contribute equally to balanced error rate, even though there are more impostor comparisons.

For the Tide transfer evaluation we use a separate verification score and a threshold chosen on development commands. We retain that threshold on the three LibriSpeech partitions [9]. These results measure transfer from a command model to a new objective.

**Table 18.** Speaker verification. Balanced error rate in percent averages false acceptance and false rejection. A and B are speaker specialists. Adjusted uses a different scoring rule for B. The last column is a transfer test.

| Source | Speakers | Queries | A | B | B adjusted | Omega Tide |
| --- | ---: | ---: | ---: | ---: | ---: | ---: |
| Command replay | 371 | 1,454 | 18.07 | 9.47 | 9.68 | 33.60 |
| LibriSpeech test-clean | 40 | 2,540 | 20.90 | 39.22 | 13.30 | 34.45 |
| LibriSpeech dev-clean | 40 | 2,623 | 18.34 | 36.69 | 11.00 | 38.68 |
| LibriSpeech test-other | 33 | 2,873 | 18.05 | 35.63 | 11.06 | 36.29 |

The relative order of A and B on commands reverses on the three LibriSpeech collections. The adjusted version of B uses the same enrollment choices. Its lower error on LibriSpeech shows how strongly a decision rule can affect verification results.

Tide’s balanced error ranges from 33.60% to 38.68%. Its command accuracy in Table 17 therefore provides little guidance on its suitability for speaker verification. The two tasks use different targets and different measures of error.

## 9.3 Activity in continuous recordings

HAPT [6] provides six smartphone sensor channels. Twenty-one participants supply training data. Nine evaluation participants contribute 7,424 labeled endpoints across 19 recordings. We compare independent windows with uninterrupted histories for each recording.

**Table 19.** HAPT activity recognition. Participant-mean macro F1 in percent for independent windows and continuous records. The last column restricts continuous scoring to transition classes.

| System | Independent windows | Continuous | Transitions |
| --- | ---: | ---: | ---: |
| **Omega Tide** | 70.56 | 68.17 | 55.25 |
| Recurrent reference | 70.25 | 69.60 | 59.93 |
| GRU + FF | 67.38 | 67.58 | 54.88 |
| GRU | 62.69 | 43.34 | 32.26 |
| Temporal convolution | 62.21 | 61.66 | 46.75 |
| Attention | 62.34 | 18.25 | 10.01 |
| Mamba-2 reference | 68.23 | 69.43 | 56.87 |
| RWKV-7 reference | 67.17 | 68.04 | 55.62 |
| GLA reference | 64.21 | 56.19 | 39.31 |
| Gated DeltaNet | 63.24 | 64.44 | 51.34 |

For Tide, participant-mean macro F1 declines from 70.56% in independent windows to 68.17% in continuous evaluation. The recurrent reference scores 69.60% in continuous evaluation and 59.93% on transitions. The transition column concerns only a subset of the activity classes. It cannot be averaged with the other two columns.

# 10 Pedestrian forecasting

## 10.1 Overhead video

We extend the motion study [2] with a comparison on the same annotated trajectories. Two recordings at each of eight sites contribute 21,802 endpoints. We measure prediction error 32 frames ahead and average over recordings within each site.

Velocity Kalman has the smallest error at all eight sites. The mean error for Tide lies between those of Velocity Kalman and the window MLP. The size of the difference varies by site. The gaps at coupa and gates are 0.0487 and 0.1611 points, respectively.

**Table 20.** Overhead pedestrian forecasts on the Stanford Drone Dataset [11]. Endpoint error is a percentage of image diagonal. The overall mean gives equal weight to sites.

| Site | Reference | Candidate | Window MLP | Velocity Kalman | Omega Tide |
|---|---:|---:|---:|---:|---:|
| bookstore | 1.1230 | 0.7414 | 0.4670 | 0.2165 | 0.2900 |
| coupa | 1.0841 | 0.6258 | 0.3680 | 0.2151 | 0.2638 |
| deathCircle | 1.1761 | 0.7260 | 0.4390 | 0.2169 | 0.2910 |
| gates | 1.1993 | 0.7694 | 0.5348 | 0.1749 | 0.3360 |
| hyang | 1.2059 | 0.8606 | 0.5096 | 0.2651 | 0.3314 |
| little | 1.1877 | 1.0283 | 0.7522 | 0.3671 | 0.5069 |
| nexus | 1.2696 | 0.6622 | 0.4014 | 0.2059 | 0.2835 |
| quad | 0.9827 | 0.4723 | 0.3456 | 0.0735 | 0.2068 |
| Mean | 1.1536 | 0.7358 | 0.4772 | 0.2169 | 0.3137 |

## 10.2 Ground-level video

We use six videos from MOT15, seven from MOT17 and four from MOT20. An endpoint enters the comparison only if the target remains observable. The different collections therefore sample different motions and degrees of occlusion.

Tide has lower error than Velocity Kalman on all three collections. Smoothed velocity has the lowest error on MOT15 and MOT20, while the window MLP has the lowest on MOT17. We use the same units as in Table 20.

**Table 21.** Ground-level pedestrian forecasts after 32 frames [12, 13]. Each eligible video has equal weight. Lower endpoint error is better. MOT15, MOT17 and MOT20 contribute 448, 5,851 and 65,589 endpoints.

| Predictor | MOT15 | MOT17 | MOT20 |
|---|---:|---:|---:|
| **Omega Tide** | 6.7149 | 4.1007 | 0.9745 |
| Last point | 12.6674 | 5.0101 | 2.7534 |
| Mean velocity | 7.0695 | 5.1605 | 1.7956 |
| Velocity Kalman | 6.8493 | 4.5703 | 1.1013 |
| Smoothed velocity | 6.0708 | 4.4223 | 0.8867 |
| Simple RNN | 8.7884 | 4.0783 | 1.2093 |
| GRU | 8.4852 | 4.1684 | 1.3101 |
| LSTM | 8.3694 | 4.1845 | 1.3669 |
| Window MLP | 7.7293 | 4.0501 | 1.2377 |
| Recurrent reference | 8.5746 | 4.2813 | 1.4526 |
| Alternative recurrent fit | 11.4952 | 12.6710 | 13.8181 |
| Recurrent candidate | 9.7515 | 4.8008 | 1.9570 |

## 10.3 Transfer to other scenes

A stationary prediction gives the lowest error on both DanceTrack panels. It also selects the correct candidate most often when the target returns and at least two choices are available. On KITTI the ordering changes. Using the last point gives nearly twice the error of Tide.

**Table 22.** Transfer to DanceTrack and KITTI [14, 15]. Dance errors are percentages of the diagonal. KITTI uses pixels. Nearest is the correct nearest-candidate rate in percent on eligible DanceTrack validation returns.

| Predictor | Dance 25 | Dance 12 | KITTI | Nearest |
|---|---:|---:|---:|---:|
| **Omega Tide** | 6.3904 | 6.8497 | 99.06 | 55.26 |
| Last point | 4.9678 | 5.0240 | 194.37 | 62.88 |
| Smoothed velocity | 7.3707 | 8.3775 | 98.51 | 51.77 |
| Velocity Kalman | 7.0939 | 7.5777 | 97.06 | 52.61 |
| Window MLP | 6.1063 | 6.5529 | 119.21 | 55.65 |
| Recurrent reference | 6.1929 | 6.4582 | 125.05 | 53.34 |
| Recurrent candidate | 7.1115 | 7.3571 | 147.00 | 45.80 |
| Compressed candidate | 6.8062 | 7.0122 | 146.57 | 47.23 |

# 11 Re-association and complete trajectories

## 11.1 When the target is absent

For each aerial case we score one decision with the target present and another after removing it from the set of candidates. We give credit for the pair only if the system finds the correct target in the first case and declines to link in the second. Box dimensions are available.

Tide and Velocity Kalman differ by 0.01 percentage points on the paired score. We also measure incorrect links when the target is naturally absent. On those cases Velocity Kalman has a slightly lower false-link rate. Neither small difference establishes a reliable advantage.

**Table 23.** Aerial re-association in percent. Present, Removed and Both cover 2,819 paired cases. False link counts incorrect links among 953 naturally absent targets. Lower false-link rates are better.

| Predictor | Present | Removed | Both | False link |
|---|---:|---:|---:|---:|
| **Omega Tide** | 98.34 | 98.16 | 96.50 | 2.55 |
| Last point | 89.22 | 97.91 | 87.62 | 3.57 |
| Velocity Kalman | 98.37 | 98.12 | 96.49 | 2.52 |
| Window MLP | 97.33 | 98.21 | 95.62 | 2.55 |
| Recurrent reference | 81.18 | 96.23 | 79.57 | 2.87 |
| Recurrent candidate | 92.59 | 98.16 | 91.00 | 3.01 |

## 11.2 Recoverable targets

We interrupt annotated tracks for a specified number of frames in MOT17. Only starts for which recovery is possible contribute to the correct-link rate. The number of recoverable starts falls from 5,851 at one frame to just 17 at 1,024 frames.

At 32 frames Tide links the right target in 68.96% of cases on a video-mean basis. At 256 frames the rate is 16.16%. Both the duration and the set of trajectories change, so the comparisons across rows cannot isolate the effect of time alone.

**Table 24.** Artificial gaps in MOT17. Correct-link percentages are video means for recoverable starts. The longest gap has only one contributing video.

| Frames | Starts | Recoverable | Kalman | MLP | Reference | Candidate | Omega Tide |
|---|---:|---:|---:|---:|---:|---:|---:|
| 1 | 5,945 | 5,851 | 97.28 | 99.63 | 99.54 | 99.61 | 99.67 |
| 8 | 5,894 | 5,473 | 89.53 | 92.72 | 92.02 | 90.14 | 93.00 |
| 32 | 5,705 | 4,587 | 66.15 | 68.46 | 67.95 | 63.95 | 68.96 |
| 64 | 5,447 | 3,846 | 45.10 | 45.46 | 44.71 | 42.52 | 45.51 |
| 128 | 4,974 | 2,913 | 28.89 | 32.96 | 30.87 | 27.20 | 32.10 |
| 256 | 4,225 | 1,872 | 16.52 | 16.98 | 11.65 | 13.45 | 16.16 |
| 512 | 2,470 | 689 | 11.05 | 17.03 | 8.65 | 19.15 | 18.55 |
| 1,024 | 40 | 17 | 5.88 | 60.78 | 15.69 | 33.33 | 33.33 |

## 11.3 Complete videos

We hold detections fixed on seven MOT17 videos. Each modified tracker applies the same verification rule to proposed joins. Higher HOTA and IDF1 scores indicate better tracking and identity preservation. Fewer switches indicate fewer changes in the identity assigned to a target.

Relative to unmodified ByteTrack, Tide gains 0.408 HOTA and 0.632 IDF1 points. Velocity Kalman gives the highest mean on both metrics and the fewest switches. The number of accepted joins alone cannot tell us how often the tracker joined two fragments of the same trajectory.

**Table 25.** Complete MOT17 tracking with fixed ByteTrack detections [16]. HOTA and IDF1 are video means [17, 18]. Switches and joins are totals over 5,316 frames averaged across fits. A dash marks an inapplicable count.

| Predictor | HOTA | IDF1 | Switches | Joins |
|---|---:|---:|---:|---:|
| **Omega Tide** | 45.640 | 54.227 | 685.3 | 64.0 |
| ByteTrack | 45.232 | 53.595 | 716.0 | - |
| Recurrent reference | 45.800 | 54.394 | 685.7 | 65.3 |
| Recurrent candidate | 45.462 | 53.956 | 689.7 | 63.7 |
| Velocity Kalman | 45.863 | 54.571 | 683.0 | 73.0 |
| Smoothed velocity | 45.688 | 54.244 | 689.0 | 62.0 |
| Last point | 45.720 | 54.230 | 688.0 | 71.0 |

# 12 Versioned events and delayed decisions

## 12.1 Updating a record

Each system receives the same events and query. The highest version determines the answer even if events arrive out of order. A later deletion can leave no value to return. An unseen entry also requires an explicit absence response.

We fit each new task on its original training data and keep Tide’s language weights fixed. Each test contains 120 families. Three fits give 360 family evaluations for each learned system. A deterministic rule runs once on each family.

**Table 26.** Versioned events. A family passes only when all 16 queries are correct. False value measures a concrete answer for a deleted or unseen entry. Rates are percentages.

| Predictor | Query ↑ | Family ↑ | False value ↓ | Complete families |
| --- | ---: | ---: | ---: | ---: |
| **Omega Tide, adapted** | 49.57 | 0.00 | 13.96 | 0/360 |
| Recurrent reference | 49.53 | 0.00 | 24.24 | 0/360 |
| Recurrent candidate | 93.37 | 46.39 | 1.18 | 167/360 |
| GRU + FF | 46.28 | 0.00 | 28.26 | 0/360 |
| LSTM + FF | 49.15 | 0.00 | 10.24 | 0/360 |
| Attention | 91.18 | 45.83 | 4.34 | 165/360 |
| GRU | 49.91 | 0.00 | 2.15 | 0/360 |
| TDNN | 49.98 | 0.00 | 0.42 | 0/360 |
| Mamba-2 reference | 48.02 | 0.00 | 14.55 | 0/360 |
| RWKV-7 reference | 51.22 | 0.00 | 14.93 | 0/360 |
| GLA reference | 53.98 | 0.00 | 24.72 | 0/360 |
| Gated DeltaNet | 50.89 | 0.00 | 19.72 | 0/360 |
| Last arrival | 74.48 | 9.17 | 25.83 | 11/120 |
| Last eight | 90.52 | 50.00 | 9.17 | 60/120 |
| Last twelve | 100.00 | 100.00 | 0.00 | 120/120 |
| Dictionary | 100.00 | 100.00 | 0.00 | 120/120 |

## 12.2 Acting before a deadline

The paired test changes whether a request is eligible for execution. A correct pair requires execution on the eligible side of the deadline and refusal on the other. Tide never grants a request, so its zero error rate on ineligible requests comes with zero successful grants.

Tide completes no family on either task. The dictionary rule completes every family on both. The 120/120 count here covers families of related requests. The same count in Table 1 covers individual digit predictions across three fits. The units and the systems differ.

**Table 27.** Delayed decisions. A family contains 24 queries. Grant measures execution among eligible requests and Error among ineligible requests. Pair requires correct decisions on both sides of the deadline. All rates are percentages.

| Predictor | Query ↑ | Family ↑ | Grant ↑ | Error ↓ | Pair ↑ |
| --- | ---: | ---: | ---: | ---: | ---: |
| **Omega Tide, adapted** | 40.06 | 0.00 | 0.00 | 0.00 | 0.00 |
| Recurrent reference | 43.03 | 0.00 | 0.60 | 0.57 | 0.00 |
| Recurrent candidate | 70.32 | 0.00 | 70.88 | 16.64 | 0.28 |
| GRU + FF | 41.67 | 0.00 | 0.00 | 0.00 | 0.00 |
| LSTM + FF | 41.67 | 0.00 | 0.00 | 0.00 | 0.00 |
| Attention | 71.16 | 0.00 | 60.23 | 18.40 | 0.00 |
| GRU | 41.63 | 0.00 | 0.00 | 0.00 | 0.00 |
| TDNN | 41.78 | 0.00 | 0.00 | 0.00 | 0.00 |
| Mamba-2 reference | 42.08 | 0.00 | 0.88 | 0.66 | 0.00 |
| RWKV-7 reference | 48.16 | 0.00 | 13.24 | 6.57 | 0.00 |
| GLA reference | 49.80 | 0.00 | 22.04 | 9.44 | 0.14 |
| Gated DeltaNet | 47.66 | 0.00 | 22.13 | 10.56 | 0.00 |
| Ignore expiry | 91.67 | 0.00 | 100.00 | 11.11 | 0.00 |
| Last eight | 89.86 | 42.50 | 81.25 | 0.00 | 81.25 |
| Last twelve | 100.00 | 100.00 | 100.00 | 0.00 | 100.00 |
| Dictionary | 100.00 | 100.00 | 100.00 | 0.00 | 100.00 |
| Key and fitted split | 100.00 | 100.00 | 100.00 | 0.00 | 100.00 |

# 13 Laboratory replay

## 13.1 Timeliness and false alerts

We replay 196 mechanical-abuse experiments from a laboratory archive [10]. A temperature-defined event occurs in 66 records. An alert counts as timely only if the first confirmed alert falls within the 120 seconds before that event. For the other 130 records we count any confirmed alert as a false alert.

## 13.2 Calibration and evaluation

Each of nine folds uses five source families for training, three for calibration and one for evaluation. We adapt Tide with supervision while keeping its language weights fixed. The calibration criterion permits alerts on at most 5% of negative calibration records. We then apply the selected threshold to the held-out family.

**Table 28.** Continuous laboratory replay [10]. Each fit covers the same 66 positive and 130 negative records. Counts pool the three fits. Timely and false-alert rates use different denominators.

| System | Timely /198 | Timely % | False alerts /390 | False % |
| --- | ---: | ---: | ---: | ---: |
| **Omega Tide, adapted** | 14 | 7.07 | 44 | 11.28 |
| Recurrent reference | 22 | 11.11 | 77 | 19.74 |
| Recurrent candidate | 3 | 1.52 | 58 | 14.87 |
| GRU + FF | 29 | 14.65 | 55 | 14.10 |
| GRU | 36 | 18.18 | 63 | 16.15 |
| Temporal convolution | 14 | 7.07 | 40 | 10.26 |

Tide gives 14 timely alerts in 198 positive evaluations and 44 false alerts in 390 negative evaluations. These are three evaluations of each original trace. GRU achieves the highest timely rate at 18.18%. Temporal convolution matches Tide’s timely rate and gives the lowest false-alert rate, 10.26% against 11.28% for Tide.

All six systems exceed the calibration limit on the held-out records. A low timely rate could reflect either missed events or alerts outside the scoring window. The two aggregate rates do not separate these causes. The replay provides no evidence of reliable performance in a live warning system.

# 14 Discussion

## 14.1 What carries over to new text?

The reduction in coding cost relative to Ω-II-R persists on fresh documents. The magnitude changes with the sample. The two systems differ by 0.3605 BPB on the comparison panel and 0.2315 BPB on the fresh panel. Only the first of these samples supports the thirteen-system comparison.

The state measurement in Table 1 concerns the history retained for one language stream. It cannot establish the total memory required to run the model or the cost of generating an answer.

## 14.2 What does recall establish?

Changing a digit changes the correct answer in a way we can verify directly. Tide follows every tested change at a gap of 4,096 tokens on the digit panel. That panel contains only twenty distinct pairs, and even the larger bilingual test is sensitive to the wording of the question.

The natural-language results give a different picture. Supplying a list of candidates raises exact completions substantially. Given no choices, the model rarely supplies both answers in the passage exchange test. The dialogue results also show that preserving all required fields remains difficult.

# 15 Conclusion

Omega Tide achieves the lowest BPB among thirteen systems on the common panel and recovers all tested digits after 4,096 intervening tokens. Its advantage in coding cost over Ω-II-R also holds on a fresh sample. The results support using Tide as a language prediction baseline. Free completion, dialogue and decisions under changing conditions still require separate evaluation.

# Evaluation and availability

## Scope of the evidence

The comparisons use fitted systems from this study and earlier evaluations [1, 2]. Several collections, including the CrossWOZ test conversations, had been used previously. The fresh language sample in Table 2 is reported separately. Comparisons with published architectures concern local implementations.

## Access and responsibility

We report aggregate outcomes and scoring conditions. We keep the second-generation implementation and weights private, which limits independent replication. AI tools assisted with implementation, consistency checks and manuscript preparation. The authors are responsible for the experiments and their interpretation.